\documentclass{article}
\ifdefined\XeTeXversion\else\usepackage[utf8]{inputenc}\fi
\usepackage[T1]{fontenc}
\usepackage{graphicx}
\usepackage{technical_report}
\usepackage{amsmath,amssymb}
\ifdefined\pdfminorversion\pdfminorversion=7\fi
\usepackage{booktabs,tabularx}
\usepackage{caption,subcaption}
\usepackage{enumitem}
\usepackage{xurl}
\usepackage{algorithm}
\usepackage[noend]{algpseudocode}

\setlist[itemize]{leftmargin=1.4em,itemsep=2pt,topsep=3pt}

\algrenewcommand\algorithmicrequire{\textbf{Input:}}
\definecolor{RSIIncrease}{HTML}{B83232}
\definecolor{RSIDecrease}{HTML}{17814B}
\newcommand{\rsiup}[1]{\textcolor{RSIIncrease}{#1}}
\newcommand{\rsidown}[1]{\textcolor{RSIDecrease}{#1}}
\newcommand{\rsiflat}[1]{\textcolor{gray}{#1}}
\newlength{\rsideltawidth}
\newcommand{\rsideltaas}[1]{\settowidth{\rsideltawidth}{\scriptsize #1}}
\rsideltaas{($-$0.00)}
\newcommand{\rsichange}[2]{#1\hspace{0.55em}\makebox[\rsideltawidth][l]{\scriptsize #2}}
\newcommand{\tablegroup}[2]{\multicolumn{#1}{@{}l}{\textit{#2}}\\}

\title{Continual Self-Improvement for Personal Agents}
\author{\bfseries ModelScope}
\reportlink{\github}{https://github.com/modelscope/twinkle}
\reportlink{\github}{https://github.com/modelscope/twinkle/tree/main/cookbook/rsi}
\hypersetup{pdftitle={Self-Improving Personal Agents Technical Report},pdfauthor={ModelScope}}

\begin{document}
\ifdefined\XeTeXversion\fi
\maketitle

\begin{abstract}
Reinforcement learning with verifiable rewards (RLVR) has unlocked strong reasoning and tool-use capabilities in large language models, yet bringing recursive self-improvement (RSI) to personal agents remains constrained by the cost of authoring user-specific tasks and verifiers without eroding general competence. We present an open-source framework for \emph{data-free agentic RSI} in which a single shared policy acts as both proposer and solver inside isolated, tool-equipped executable environments. To prevent autonomous exploration from collapsing onto familiar topics (\emph{knowledge preference}), we introduce coverage-oriented curriculum initialization via knowledge trees, local embedding-space seed sampling, and user-supplied context, alongside an experimental parametric memory module (\emph{Memory Pendant}) coupled through a learned token-level router. Within the training loop, task construction follows an artifact-first \emph{do--check--describe} order. The policy builds an artifact in a sandbox, an API model drafts a Python verifier against the resulting workspace, and the task statement is written after mutation testing. Solver rollouts on reset workspaces supply empirical pass rates that drive a shifted-Gaussian difficulty reward (peaking near 25\% success). We pair this reward with within-group novelty scoring and jointly optimize proposer and solver trajectories with Group Relative Policy Optimization (GRPO). Without a curated training set of problems and solutions, self-evolved Qwen3 instruct models at all three scales achieve higher mean scores across ten reasoning, knowledge, and coding benchmarks. The 4B model improves on all ten, gaining $1.73$ percentage points on average. On a four-choice prediction task derived from PersonalWAB, a shared adapter trained on other users improves accuracy with the same user context. In a separate experiment, fine-tuning on each user's own history yields a mean paired gain of $3.33$ percentage points across 100 users. We also document historical training failures, parametric memory trade-offs, and an end-to-end engineering audit (\texttt{pr-world-smoke-3}). The environment interfaces, task synthesis pipeline, and training cookbook are available in Twinkle at \url{https://github.com/modelscope/twinkle}.
\end{abstract}

\begin{center}
\captionsetup{hypcap=false}
\includegraphics[width=\linewidth]{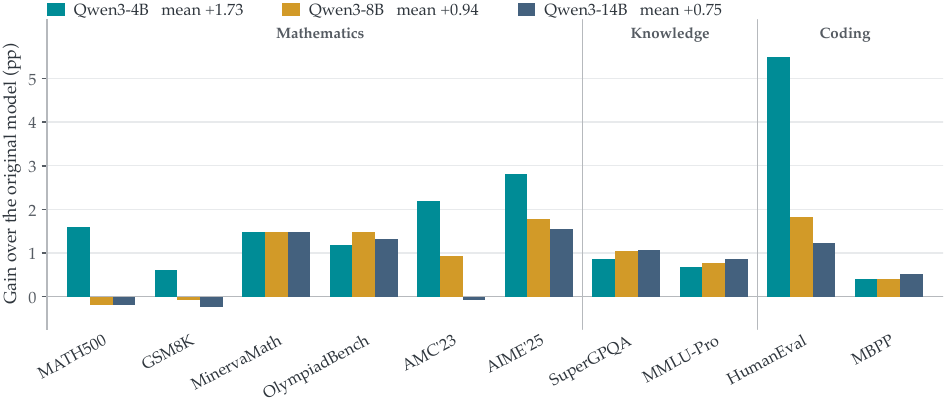}
\captionof{figure}{\textbf{Self-improvement across three model sizes.} Bars show the change from the original instruction-tuned model in percentage points. The legend gives the mean change over the ten benchmarks. Qwen3-4B improves on all ten, and seven benchmarks improve at every scale. Table~\ref{tab:rsi} reports the full scores.}
\label{fig:headline}
\end{center}

\vfill
\newpage

\begingroup
\hypersetup{linkcolor=black}
\setcounter{tocdepth}{2}
\tableofcontents
\endgroup
\clearpage

\section{Introduction}
\label{sec:introduction}

Large language model (LLM) agents are transitioning from static conversational assistants into persistent collaborators embedded in everyday work and personal workflows. \emph{Personal agents} are designed to adapt continuously to the specific tools, data, and domain knowledge of the individual they serve. Recursive self-improvement (RSI) offers a principled path toward such continual adaptation, allowing an agent to synthesize its own learning curriculum from its current capabilities and iteratively refine its policy through interaction~\citep{Yin_2025_GodelAgent,novikov2025alphaevolvecodingagentscientific,zhang2025dgm,duan2026aibuilthumansgenuine,liu2026sage}. While reinforcement learning with verifiable rewards (RLVR) has proven highly effective at eliciting complex reasoning and tool use at scale~\citep{deepseekai2025deepseekr1,jin2025searchr1,wei2025swerl,mimo2026v26}, centralized RLVR pipelines rely heavily on curated problem sets and hand-engineered verifiers. Translating this paradigm to individual users exposes two fundamental bottlenecks: authoring reliable tasks and verifiers for every user's idiosyncratic workspace is prohibitively expensive, while narrow local adaptation risks eroding the model's general capabilities~\citep{chen2025retaining}.

In this technical report, we introduce an open-source framework for \emph{data-free agentic RSI} designed to make continual personal-agent training practical, reproducible, and controllable. A single shared policy acts as both proposer and solver inside isolated, tool-equipped executable environments without requiring a pre-collected dataset of question--answer pairs~\citep{zhao2025absolutezero,qi2025webrl}. Motivated by evidence that reasoning RL primarily sharpens how a model samples and composes its latent capabilities~\citep{yue2025reasoning}, our workflow uses verifiable execution feedback to steer autonomous exploration toward user-relevant domains while preserving broad reasoning and coding competence.

A central challenge in data-free self-improvement is curriculum initialization, which determines both where exploration begins and which behaviors receive reinforcement. Although LLMs can synthesize instructions from scratch~\citep{xu2025magpie}, in our exploratory runs unconstrained self-generation ran into what we call \emph{knowledge preference}: the topics a model spontaneously selects cover only a narrow slice of the knowledge it is actually capable of applying, causing autonomous exploration to collapse onto familiar territory. We counter this failure mode through two complementary initialization pathways. First, for explicit curriculum control, we construct coverage-oriented knowledge trees, perform local embedding-space seed sampling, and allow users to anchor exploration in their own domain materials or past interaction trajectories. Second, as an experimental parametric alternative, we introduce \emph{Memory Pendant}, a separately pretrained memory decoder coupled to the base policy via a learned token-level router, enabling reusable domain knowledge injection at decoding time without reprocessing raw corpora on every training run.

Building on this initialization, the agent improves through a closed proposer--solver loop engineered to prevent degenerate tasks and unfaithful verification. Task construction follows an artifact-first \emph{do--check--describe} order: the policy first executes a self-initiated task inside a reproducible sandbox, a Python verifier is then drafted and mutation-tested against the resulting workspace, and only afterward is the task statement formulated. While the policy under training performs every environment interaction, in the runs reported here an API model drafts the verifier and task statement from the recorded build history and workspace, and only policy-generated tokens receive gradient. The same policy, acting as solver, attempts the task from a reset workspace, yielding empirical pass rates that serve as both difficulty filters and learning signals. To keep the curriculum near the frontier of the model's capability without collapsing into repetitive variants, we pair a shifted-Gaussian difficulty reward (peaking at two successes in eight attempts) with within-group novelty scoring. Proposer and solver trajectories are jointly optimized with Group Relative Policy Optimization (GRPO)~\citep{shao2024deepseekmath}, tightly coupling curriculum evolution to policy updates across rounds. Figure~\ref{fig:personal-agent-method} illustrates the complete workflow.

We implement the complete pipeline in the RSI cookbook of Twinkle~\citep{twinkle,zhao2026twinklecomposabletrainingasaserviceinfrastructure}, with modular tool profiles, reproducible workspace fixtures, and persistent task ledgers. We evaluate the framework along two complementary axes: general capability growth without curated data and longitudinal adaptation to individual user histories. We make four contributions.
\begin{itemize}
    \item \textbf{A data-free agentic RSI framework.} We release an open-source proposer--solver pipeline inside isolated, tool-equipped sandboxes that pairs artifact-first \emph{do--check--describe} task construction and mutation-tested verification with difficulty and novelty rewards and joint GRPO optimization (Section~\ref{sec:method}).
    \item \textbf{Coverage-oriented exploration and parametric memory.} Knowledge trees, local embedding-space seed sampling, and user-supplied context counter \emph{knowledge preference}, while \emph{Memory Pendant} offers an experimental parametric route to reusable domain knowledge (Sections~\ref{sec:curriculum-initialization} and~\ref{sec:memory-pendant}).
    \item \textbf{General capabilities and personalization.} Self-evolved Qwen3-4B, 8B, and 14B instruct models gain $1.73$, $0.94$, and $0.75$ percentage points on average across ten reasoning, knowledge, and coding benchmarks, with the 4B model improving on all ten and seven benchmarks improving at every scale (Section~\ref{sec:main-results}). On a longitudinal four-choice prediction task derived from PersonalWAB~\citep{cai2025personalwab}, a shared 4B adapter trained on other users improves accuracy by $2.35$ points, while separately adapting to each user's own history yields a mean paired gain of $3.33$ points across 100 users (Section~\ref{sec:personal}).
    \item \textbf{A transparent engineering record.} We document how a self-generated curriculum lost training value in earlier runs, the trade-off between prediction quality and generation diversity when parametric memory is attached, and an end-to-end integration audit, including the defects it exposed (Sections~\ref{sec:memory-ablations} and~\ref{sec:failure-cases}, Appendix~\ref{app:engineering}).
\end{itemize}

The remainder of this report is organized as follows. Section~\ref{sec:method} presents the method, from curriculum initialization and Memory Pendant to task construction, rewards, and joint policy optimization. Section~\ref{sec:experiments} describes the experimental setup, reports the general and personal benchmark results, and studies the memory module and router objectives. Section~\ref{sec:failure-cases} analyzes failures observed in historical training runs, including supervised fine-tuning on RSI trajectories. Section~\ref{sec:conclusion} concludes and discusses limitations. Appendices~\ref{app:implementation} and~\ref{app:personal} give implementation details and the personalization protocol, while Appendices~\ref{app:router} and~\ref{app:engineering} report the judge-based router study and the engineering validation run.

\section{Method}
\label{sec:method}

\subsection{Overview}
\label{sec:method-overview}

\begin{figure}[t]
    \centering
    \includegraphics[width=\linewidth]{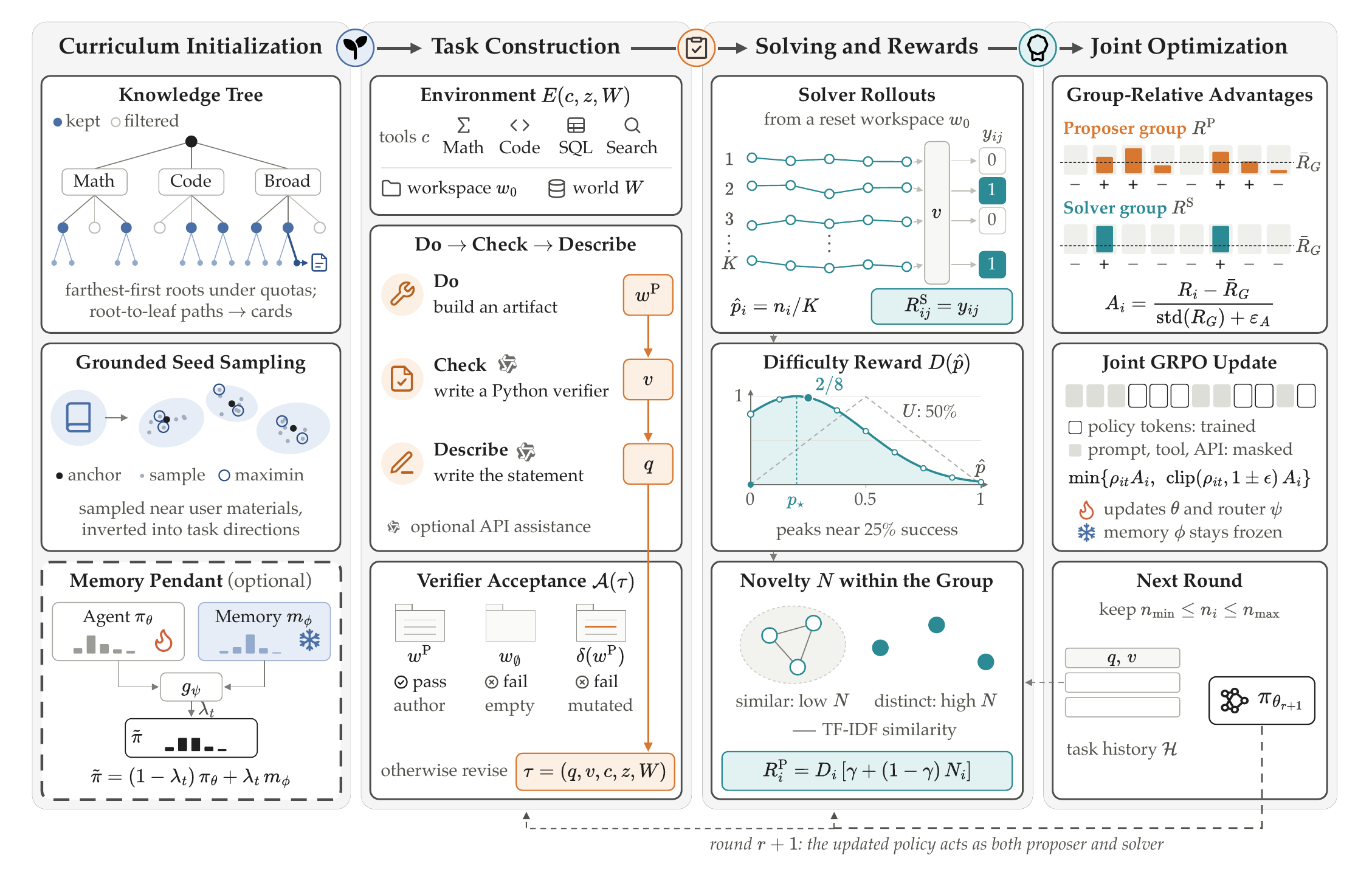}
    \caption{\textbf{One policy proposes and solves tasks.} Starting from a seed, the agent builds an artifact and then tries to reproduce the requested work from a clean workspace. The difficulty curve shows the Gaussian before the zero-success override in Figure~\ref{fig:difficulty-reward}.}
    \label{fig:personal-agent-method}
\end{figure}

In each round $r$, one policy $\pi_{\theta_r}$ plays two roles (Figure~\ref{fig:personal-agent-method}). As the proposer, it creates a group of tasks from a common starting prompt. As the solver, it attempts each verified task several times from a reset workspace. The solver earns credit for passing the verifier. The proposer earns the most credit for distinct tasks that the current solver can complete only some of the time. We compare trajectories within each role and update the shared policy jointly.

An environment $E(c,z,W)$ specifies a tool profile $c$, a workspace initialization procedure $z$ and optional read-only data $W$ accessible through queries and retrieval. Each proposal group shares a tool profile selected by its knowledge seed or by rotating across environments. Every solver attempt uses the same tools and initial inputs. Resetting the workspace removes the proposer's outputs and prevents one attempt from inheriting another's work.

We call this loop \emph{data-free} because it generates its own tasks and candidate solutions without a curated set of task--solution pairs. Topics, knowledge cards and interaction summaries can guide exploration. Two extensions use additional data explicitly. Memory Pendant learns from a text corpus, and the personalization experiments construct examples from user histories.

\subsection{Curriculum Initialization}
\label{sec:curriculum-initialization}

\paragraph{Constructing the knowledge tree.} To control which topics the agent explores, we first build a bank of starting points, or seeds. The model proposes broad areas of knowledge and candidate root subjects. We remove incoherent entries and lexical near-duplicates, pool the model's hidden states for each candidate, then center and normalize the resulting embeddings. Clustering the broad areas reveals concentrations of related topics with dissimilar names.

We reserve slots for general subjects, mathematics and programming. For general subjects, we also limit how often a cluster or content term can occur. After selecting the first root, we choose each subsequent candidate to maximize its minimum cosine distance from the selected roots,
\begin{equation}
    \nu_{m+1}\in\underset{\nu\in\mathcal{F}(S_m^{\mathrm{tree}})}{\arg\max}
    \ \min_{\mu\in S_m^{\mathrm{tree}}}\bigl(1-e_\nu^{\mathsf T}e_\mu\bigr),
    \label{eq:tree-construction}
\end{equation}
where $S_m^{\mathrm{tree}}$ contains the selected roots, $e_\nu$ is a normalized topic embedding and $\mathcal{F}(S_m^{\mathrm{tree}})$ contains candidates satisfying the quota, concentration and duplicate constraints. Each selected root is expanded into concrete leaves, which undergo coherence screening and diversity selection. We then generate short knowledge cards for the root-to-leaf paths. The resulting tree $\mathcal{T}=(V,\mathcal{E})$ and its cards form the seed bank for training.

The sampler visits every anchor in the bank $\mathcal{B}$ once in a seeded random order before reuse. If $\mathcal{B}_d$ contains the entries for domain $d$, that domain accounts for $|\mathcal{B}_d|/|\mathcal{B}|$ of each traversal. This controls exposure at the proposal stage. The distribution of tasks that reach training also depends on verification and solver success.

\paragraph{Sampling from supplied knowledge.} Users can also provide domain materials or summaries of earlier interactions. To generate seeds near supplied materials, we project their embeddings onto leading principal components and whiten the projected coordinates to obtain anchors $\mathbf{x}_i$. For each anchor, we estimate a covariance from its nearest neighbors and regularize it toward an isotropic covariance to obtain $\Sigma_i$. We draw candidate points within a bounded neighborhood,
\begin{equation}
    \mathbf{u}=\mathbf{x}_i+L_i\boldsymbol{\eta},\qquad
    L_iL_i^{\mathsf T}=\Sigma_i,\qquad
    \boldsymbol{\eta}\sim\mathcal{N}(0,I)\ \text{conditioned on }\|\boldsymbol{\eta}\|_2\leq R_{\mathrm{loc}}.
    \label{eq:local-seed-sampling}
\end{equation}
The radius $R_{\mathrm{loc}}$ limits displacement in units of the local standard deviation along each principal axis of $\Sigma_i$.

We select a dispersed subset of the candidate pool $\mathcal{C}$ through greedy maximin sampling. The first point is the candidate farthest from its nearest source anchor. Each subsequent point maximizes its minimum distance from the selected set $S_m^{\mathrm{seed}}$,
\begin{equation}
    \mathbf{u}_{m+1}\in\underset{\mathbf{u}\in\mathcal{C}\setminus S_m^{\mathrm{seed}}}{\arg\max}
    \ \min_{\mathbf{u}'\in S_m^{\mathrm{seed}}}\|\mathbf{u}-\mathbf{u}'\|_2,
    \qquad S_m^{\mathrm{seed}}=\{\mathbf{u}_1,\ldots,\mathbf{u}_m\}.
    \label{eq:maximin-seeds}
\end{equation}
We map each selected point back to the original embedding space. For inversion we use a soft prefix $P$, a representation also used in context compression~\citep{tang-etal-2026-gmsa}. With the language model frozen, we optimize $P$ to align its pooled representation $f(P)$ with the target embedding $\bar e$,
\begin{equation}
    P^\star\in\underset{P}{\arg\min}\,
    \bigl[1-\cos\bigl(f(P),\bar e\bigr)\bigr].
    \label{eq:prefix-inversion}
\end{equation}
From the optimized prefix, the model generates a task direction, a required artifact and associated constraints. We check the resulting seed bank for re-embedding consistency and duplicates before using it to initialize RL.

\paragraph{Knowledge delivery.} For each anchor card, we schedule one knowledge-conditioned group and one open-ended group in a reproducible order. Both use the tool profile selected for the anchor. Only the knowledge-conditioned group receives the card text.

\subsection{Memory Pendant}
\label{sec:memory-pendant}

Language models can draw on knowledge graphs~\citep{Liu_2025_ICCV,liu2027memverse} and parametric memory~\citep{cao2025memorydecoder,wei2026memory,wang2026memsft,internlm2026memdec}. In Memory Pendant, a learned router combines the agent's next-token predictions with those of a separately pretrained decoder.

We pretrain a memory decoder $m_\phi$ on a corpus $\mathcal{D}_{\mathrm{mem}}$ with the next-token objective
\begin{equation}
    \mathcal{L}_{\mathrm{mem}}(\phi)
    =-\mathbb{E}_{x\sim\mathcal{D}_{\mathrm{mem}}}
    \left[\sum_{t=1}^{|x|}\log m_\phi(x_t\mid x_{<t})\right].
    \label{eq:memory-pretraining}
\end{equation}
The decoder and agent share a token vocabulary. We can reuse the same pretrained decoder across RL runs.

At decoding step $t$, both branches process the same history $h_t$. A lightweight router $g_\psi$ predicts the memory weight $\lambda_t$ from their hidden representations and uncertainty features, denoted by $\xi_\theta(h_t)$ and $\xi_\phi(h_t)$. With attachment indicator $b\in\{0,1\}$, the token distribution is
\begin{equation}
\begin{aligned}
    \lambda_t&=g_\psi\bigl(\xi_\theta(h_t),\xi_\phi(h_t)\bigr),
    \qquad 0\leq\lambda_t\leq1,\\
    \widetilde\pi_{\theta,\psi}(a\mid h_t,b)
    &=(1-b\lambda_t)\pi_\theta(a\mid h_t)
      +b\lambda_t m_\phi(a\mid h_t).
\end{aligned}
    \label{eq:memory-fusion}
\end{equation}
Setting $b=0$ recovers the agent's own predictions. With $b=1$, the router can vary the memory contribution at every token. Capping $\lambda_t$ bounds this contribution even when the router favors memory. We calibrate the router on domain and general text with both branches frozen, minimizing prediction loss while penalizing general-text loss above a specified budget.

During RL with memory attached, we keep $\phi$ frozen and update the agent and router using task feedback. Sampling and policy optimization both use the fused distribution in Equation~\eqref{eq:memory-fusion}.

\subsection{Task Construction and Verification}
\label{sec:task-construction}

Task construction follows the order \emph{do, check, describe}. Given seed $s$ and a workspace $w_0$ initialized by $z$, the proposer uses tools to build an artifact. Its completed workspace $w^{\mathrm{P}}$ serves as a candidate solution against which to test a Python verifier $v$. Once the verifier passes these tests, a task statement $q$ specifies what a fresh solver must produce. The resulting task $\tau=(q,v,c,z,W)$ is constructed as
\begin{equation}
    (s,w_0)\xrightarrow{\ \pi_{\theta_r},\,E\ }w^{\mathrm{P}}
    \xrightarrow{\ \mathrm{check}\ }v
    \xrightarrow{\ \mathrm{describe}\ }q.
    \label{eq:task-construction}
\end{equation}
The statement distinguishes inputs supplied in the workspace, inputs available through host tools and artifacts the solver must create. In the main experiments, the policy performs the environment interactions and an API model drafts the verifier and statement from the build history and workspace. Only tokens generated by the policy contribute to the training loss.

The verifier declares a set of output files $F_v$. All must exist in the completed workspace. The verifier must accept that workspace, reject an empty workspace $w_{\emptyset}$ and reject at least one mutation of the declared outputs. Write $V_v(w)=\mathbf{1}[v(w)=0]$ for a successful verifier exit and $\mathcal{M}_v$ for the set of mutations. We accept the verifier when
\begin{equation}
    \mathcal{A}(v,w^{\mathrm{P}})=
    \mathbf{1}[F_v\subseteq\mathrm{files}(w^{\mathrm{P}})]
    V_v(w^{\mathrm{P}})
    \bigl[1-V_v(w_{\emptyset})\bigr]
    \mathbf{1}\!\left[\exists\,\delta\in\mathcal{M}_v,\;
    V_v\bigl(\delta(w^{\mathrm{P}})\bigr)=0\right]=1.
    \label{eq:verifier-acceptance}
\end{equation}
We restore the original snapshot before each mutation and allow revisions to failed checks within a fixed retry budget. Rejecting a mutation establishes sensitivity to at least one error. A verifier can still miss requirements in the statement, as the examples in Section~\ref{sec:verifier-gaps} illustrate.

For each attempt, the solver receives the statement and tools in a workspace reset to $w_0$, with the original fixtures in place. The verifier remains hidden until evaluation.

\subsection{Difficulty and Novelty Rewards}
\label{sec:curriculum-rewards}

\begin{figure}[t]
    \centering
    \includegraphics[width=\linewidth]{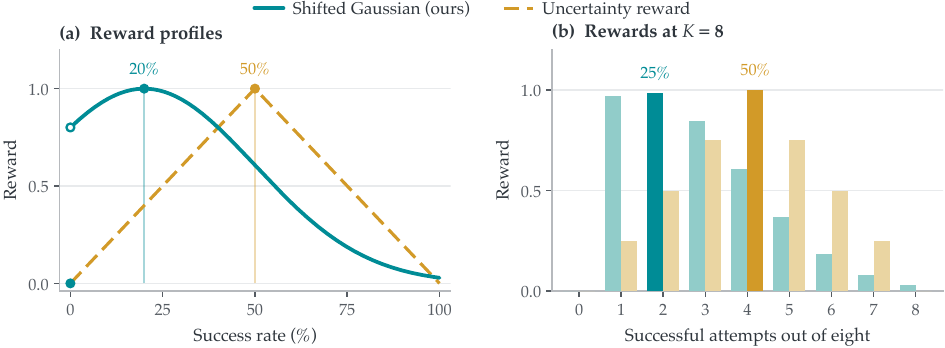}
    \caption{\textbf{Difficulty rewards with novelty fixed at one.} (a)~At zero successes the open marker gives the Gaussian value and the filled marker gives the reward used for training. (b)~With eight attempts, the shifted Gaussian favors two successes and the symmetric uncertainty reward favors four. Solid bars mark the respective maxima.}
    \label{fig:difficulty-reward}
\end{figure}

For each verified proposal $\tau_i$, we sample $K$ solver attempts from the current policy. Let $w_{ij}^{\mathrm{S}}$ be the final workspace of attempt $j$. We define the binary outcome $y_{ij}$, the number of successful attempts $n_i$ and the estimated success rate $\widehat p_i$ as
\begin{equation}
    y_{ij}=V_{v_i}(w_{ij}^{\mathrm{S}}),\qquad
    n_i=\sum_{j=1}^{K}y_{ij},\qquad
    \widehat p_i=\frac{n_i}{K}.
    \label{eq:solver-feedback}
\end{equation}
The base solver reward is $R_{ij}^{\mathrm{S}}=y_{ij}$. For the proposer, an uncertainty reward such as $U(p)=1-2|p-\tfrac12|$ favors tasks near 50\% success~\citep{huang2025rzero}. To favor harder tasks while preserving some successful attempts, we use a shifted Gaussian with a separate rule for zero successes,
\begin{equation}
    D_i=
    \begin{cases}
        \exp\!\left[-\dfrac{(\widehat p_i-p_\star)^2}{2\sigma^2}\right],
        & n_i>0,\\[3pt]
        0, & \text{otherwise}.
    \end{cases}
    \label{eq:difficulty-reward}
\end{equation}
The continuous curve peaks at $p_\star=0.2$ with width $\sigma=0.3$. For $K=8$, the nearest attainable success rate is $2/8=25\%$ (Figure~\ref{fig:difficulty-reward}). Two successes earn a difficulty reward of $0.986$, compared with $0.186$ for six successes. The symmetric reward assigns $0.5$ to both. We chose this target in exploratory runs.

To score novelty, we fit TF-IDF representations on the task history and current statements. To set the similarity threshold, we take a quantile of the within-group cosine similarities pooled over the current group and any historical groups with at least two statements. We connect statements $i$ and $j$ in the current group if $\mathrm{sim}_{ij}$ meets or exceeds this threshold. For a group with at least two statements, let $C_i$ be the connected component containing statement $i$. The raw score combines the distance to its closest neighbor with the reciprocal of its component size,
\begin{equation}
    d_i=1-\max_{j\neq i}\mathrm{sim}_{ij},\qquad
    u_i=\frac{1}{2}d_i+\frac{1}{2|C_i|}.
    \label{eq:raw-novelty}
\end{equation}
We rescale nonconstant scores within each group to $[0,1]$ to obtain $N_i$. If all scores are equal we keep their raw values, and if there is only one statement we assign it $N_i=1$. Alternatively, a judge can assess novelty relative to the current proposals and task history.

The proposer reward combines difficulty and novelty multiplicatively,
\begin{equation}
    R_i^{\mathrm{P}}=D_i\bigl[\gamma+(1-\gamma)N_i\bigr],
    \qquad 0\leq\gamma\leq1.
    \label{eq:proposal-reward}
\end{equation}
We set $\gamma=0.5$ throughout, so the novelty multiplier ranges from $0.5$ to $1$. Failed constructions receive zero reward and require no solver attempts. The rewards above exclude the optional penalty for excessive trajectory length.

All proposals from the same starting prompt form the proposer group, including failed constructions. A verified task qualifies for solver training if $n_{\min}\leq n_i\leq n_{\max}$. If any task qualifies, we select the one with the highest proposer reward, form the solver group from its attempts and record its statement, verifier and provenance in the task history. After applying length penalties, we keep each group whose rewards vary. The proposer group can therefore enter training even when no task qualifies for solver training.

\subsection{Joint Policy Optimization}
\label{sec:joint-optimization}

We use GRPO~\citep{shao2024deepseekmath} to compare proposals that share a starting prompt and, separately, solver attempts on the same task. For either role, let $R_G=(R_j)_{j\in G}$ be the rewards in a comparison group $G$ with $|G|\geq 2$. The advantage of trajectory $i\in G$ is
\begin{equation}
    A_i=\frac{R_i-\overline R_G}{\operatorname{std}(R_G)+\varepsilon_A},\qquad
    \overline R_G=\frac{1}{|G|}\sum_{j\in G}R_j,\qquad
    \operatorname{std}(R_G)^2=\frac{1}{|G|-1}\sum_{j\in G}(R_j-\overline R_G)^2.
    \label{eq:group-advantage}
\end{equation}
We use the sample standard deviation with $\varepsilon_A>0$ for numerical stability. Groups with fewer than two trajectories or no reward variation contribute no advantage signal. We compute advantages before filtering individual trajectories so that filtering leaves the group baseline unchanged.

Let $\mathcal{I}_i$ contain the policy-generated token positions in trajectory $i$, excluding prompts, tool responses and API-generated text. For token $a_{it}$ given history $h_{it}$, the importance ratio compares the updated policy with the one that collected the trajectory, $\rho_{it}=\pi_\theta(a_{it}\mid h_{it})/\pi_{\theta_{\mathrm{old}}}(a_{it}\mid h_{it})$. For a batch of $B$ trajectories, the clipped objective is
\begin{equation}
    \mathcal{J}(\theta)=\frac{1}{B}\sum_{i=1}^{B}
    \frac{1}{|\mathcal{I}_i|}\sum_{t\in\mathcal{I}_i}
    \min\!\left\{\rho_{it}A_i,
    \operatorname{clip}(\rho_{it},1-\epsilon,1+\epsilon)A_i\right\}.
    \label{eq:joint-grpo}
\end{equation}
Here $\epsilon$ controls clipping. Averaging over policy tokens within each trajectory and then over trajectories gives each role a weight proportional to its share of the batch. We bound log importance ratios for numerical stability. The main experiments also apply a Kullback--Leibler (KL) divergence penalty relative to the frozen initial policy. With Memory Pendant attached, we optimize the same objective over $(\theta,\psi)$ using
\begin{equation}
    \rho_{it}=
    \frac{\widetilde\pi_{\theta,\psi}(a_{it}\mid h_{it},b)}
         {\widetilde\pi_{\theta_{\mathrm{old}},\psi_{\mathrm{old}}}(a_{it}\mid h_{it},b)}.
    \label{eq:fused-importance-ratio}
\end{equation}
Both policies use the same frozen memory parameters $\phi$ and attachment setting $b$.

After each update, we synchronize the sampler and clear cached prefixes. The updated policy generates the next round of tasks across concurrent environments. Algorithm~\ref{alg:rsi-round} summarizes the procedure.

\begin{algorithm}[t]
\caption{One training round of data-free agentic RSI}
\label{alg:rsi-round}
\small
\begin{algorithmic}[1]
\Require policy $\pi_{\theta_r}$, seed bank $\mathcal{B}$, environments $E(c,z,W)$, task history $\mathcal{H}$
\Statex \textbf{Parameters} \quad $M$ proposals per group, $K$ attempts per task, solver eligibility range $[n_{\min},n_{\max}]$
\For{each starting prompt with tool profile $c$ and optional seed $s$ from $\mathcal{B}$}
    \For{$i=1,\ldots,M$} \Comment{proposer}
        \State initialize $R_i^{\mathrm{P}}\gets 0$
        \State \textbf{Do} \quad build an artifact in a fresh workspace initialized to $w_0$
        \State \textbf{Check} \quad test verifier $v_i$ and revise within the retry budget \Comment{Eq.~\eqref{eq:verifier-acceptance}}
        \If{construction or verification fails} \State \textbf{continue} \EndIf
        \State \textbf{Describe} \quad write statement $q_i$ to complete $\tau_i=(q_i,v_i,c,z,W)$
        \If{the statement is invalid} \State \textbf{continue} \EndIf
        \For{$j=1,\ldots,K$} \Comment{solver}
            \State attempt $q_i$ from $w_0$ and record $y_{ij}=V_{v_i}(w_{ij}^{\mathrm{S}})$
        \EndFor
        \State compute $n_i$, $\widehat p_i$ and $D_i$ \Comment{Eqs.~\eqref{eq:solver-feedback}--\eqref{eq:difficulty-reward}}
    \EndFor
    \State compute $N_i$ and $R_i^{\mathrm{P}}$ for all verified tasks in the group \Comment{Eqs.~\eqref{eq:raw-novelty}--\eqref{eq:proposal-reward}}
    \State form the proposer group from all $M$ proposals and set $I=\{i:\tau_i\text{ is verified},\ n_{\min}\le n_i\le n_{\max}\}$
    \If{$I\ne\emptyset$}
        \State select $i^\star\in\arg\max_{i\in I}R_i^{\mathrm{P}}$ and record $\tau_{i^\star}$ in $\mathcal{H}$
        \State form the solver group from the $K$ attempts on $\tau_{i^\star}$
    \EndIf
    \State apply length penalties and independently discard groups with constant rewards
    \State compute advantages in each remaining group and add eligible trajectories to the batch \Comment{Eq.~\eqref{eq:group-advantage}}
\EndFor
\State update $\theta$ and any attached router $\psi$ with GRPO on the collected batch \Comment{Eq.~\eqref{eq:joint-grpo}}
\State synchronize the sampler with the updated policy and clear cached prefixes
\end{algorithmic}
\end{algorithm}

\section{Experiments}
\label{sec:experiments}

We evaluate general capabilities before and after RSI, then test how context and training affect predictions for individual users. We study memory fusion and router objectives separately because lower prediction loss need not translate into higher task accuracy.

\subsection{Experimental Setup}
\label{sec:experimental-setup}
\label{sec:evaluation-protocol}

\paragraph{Models and training.}
We start from instruction-tuned Qwen3-4B, Qwen3-8B and Qwen3-14B~\citep{yang2025qwen3}. For each scale, GRPO updates the proposer and solver together. We use a learning rate of $5\times10^{-6}$ and a KL coefficient of $0.02$ against the frozen initial model. The rollout context limit is 40,960 tokens and the maximum training trajectory length is 16,384 tokens. Table~\ref{tab:hparams} gives the training settings.

\paragraph{Task generation and rewards.}
\label{sec:reward-settings}
Each group contains eight proposals from a common starting prompt. The policy performs all environment interactions. Qwen3.8-Max drafts the verifier and statement from the build history and workspace. We sample eight solver attempts per accepted task. We screen the proposer group separately from the solver attempts on the highest-reward task with one to seven successes. For each card, we randomly order one knowledge-conditioned group and one open-ended group. The shifted Gaussian uses $p_\star=0.2$ and $\sigma=0.3$, giving the highest reward to two successes out of eight. Tasks with no successes receive zero difficulty reward.

\paragraph{General evaluation.}
We compare each trained model with its starting checkpoint on the same benchmarks. The main suite covers MATH500~\citep{lightman2024verify}, GSM8K~\citep{cobbe2021gsm8k}, MinervaMath~\citep{lewkowycz2022minerva}, OlympiadBench~\citep{he2024olympiadbench}, AMC'23~\citep{aops_amc}, AIME'25~\citep{aime2025}, SuperGPQA~\citep{supergpqa2025}, MMLU-Pro~\citep{wang2024mmlupro}, HumanEval~\citep{chen2021humaneval} and MBPP~\citep{austin2021mbpp}. We evaluate each model on all 974 MBPP problems, including the 500 in the standard test split, and use none for RSI training. We average the ten scores with equal weight per benchmark. We use greedy decoding except on competition mathematics, where we average accuracy across 32 samples per problem. Table~\ref{tab:eval-protocol} gives sample sizes, scoring rules and decoding settings.

Historical evaluations also include AIME'24, BBEH~\citep{kazemi2025bbeh}, SQL execution on BIRD~\citep{li2023bird} and Spider~\citep{yu2018spider}, and retrieval on FreshQA~\citep{vu2024freshllms} and CRAG~\citep{yang2024crag}. These scores and the stronger HumanEval+ tests~\citep{liu2023evalplus} are reported separately from the ten-benchmark mean.

\subsection{General Benchmark Results}
\label{sec:main-results}

The mean gain over the starting model is $1.73$ percentage points at 4B, $0.94$ at 8B and $0.75$ at 14B (Table~\ref{tab:rsi}).

At 4B all ten scores rise (Figure~\ref{fig:headline}). HumanEval gains $5.49$ points, or nine problems. HumanEval+ rises from $73.17$ to $75.61$. AIME'25 leads the math gains at $2.81$ points. SuperGPQA and MMLU-Pro gain $0.86$ and $0.68$ points.

Seven benchmarks improve at every scale. All five decreases occur on MATH500, GSM8K or AMC'23. The changes on MATH500 and GSM8K at 8B and 14B each correspond to one to three problems, and the $0.08$-point drop on AMC'23 at 14B corresponds to one response out of 1,280.

\begin{table}[htbp]
\centering
\small
\caption{\textbf{General benchmark scores before and after RSI.} Scores are percentages. AMC'23 and AIME'25 use mean accuracy over 32 samples per problem and code benchmarks use pass@1. Parentheses show changes in percentage points from the original instruction-tuned model. The final row averages each column, including each change column, before rounding.}
\label{tab:rsi}
\begin{tabular*}{\linewidth}{@{\extracolsep{\fill}}lrrrrrr@{}}
\toprule
& \multicolumn{2}{c}{\textbf{4B Instruct}} & \multicolumn{2}{c}{\textbf{8B Instruct}} & \multicolumn{2}{c}{\textbf{14B Instruct}} \\
\cmidrule(lr){2-3} \cmidrule(lr){4-5} \cmidrule(l){6-7}
\textbf{Benchmark} & Original & Self-Evolved & Original & Self-Evolved & Original & Self-Evolved \\
\midrule
\tablegroup{7}{Mathematics}
MATH500 & 94.40 & \rsichange{\textbf{96.00}}{\rsiup{(+1.60)}} & 96.20 & \rsichange{96.00}{\rsidown{($-$0.20)}} & 96.00 & \rsichange{95.80}{\rsidown{($-$0.20)}} \\
GSM8K & 93.71 & \rsichange{\textbf{94.31}}{\rsiup{(+0.60)}} & 95.38 & \rsichange{95.30}{\rsidown{($-$0.08)}} & 95.91 & \rsichange{95.68}{\rsidown{($-$0.23)}} \\
MinervaMath & 59.19 & \rsichange{\textbf{60.66}}{\rsiup{(+1.47)}} & 62.87 & \rsichange{\textbf{64.34}}{\rsiup{(+1.47)}} & 62.13 & \rsichange{\textbf{63.60}}{\rsiup{(+1.47)}} \\
OlympiadBench & 75.52 & \rsichange{\textbf{76.71}}{\rsiup{(+1.19)}} & 76.41 & \rsichange{\textbf{77.89}}{\rsiup{(+1.48)}} & 79.23 & \rsichange{\textbf{80.56}}{\rsiup{(+1.33)}} \\
AMC'23 & 96.95 & \rsichange{\textbf{99.14}}{\rsiup{(+2.19)}} & 94.14 & \rsichange{\textbf{95.08}}{\rsiup{(+0.94)}} & 97.81 & \rsichange{97.73}{\rsidown{($-$0.08)}} \\
AIME'25 & 65.73 & \rsichange{\textbf{68.54}}{\rsiup{(+2.81)}} & 66.77 & \rsichange{\textbf{68.54}}{\rsiup{(+1.77)}} & 70.00 & \rsichange{\textbf{71.56}}{\rsiup{(+1.56)}} \\
\midrule
\tablegroup{7}{Knowledge}
SuperGPQA & 41.60 & \rsichange{\textbf{42.46}}{\rsiup{(+0.86)}} & 47.17 & \rsichange{\textbf{48.21}}{\rsiup{(+1.04)}} & 52.06 & \rsichange{\textbf{53.12}}{\rsiup{(+1.06)}} \\
MMLU-Pro & 69.61 & \rsichange{\textbf{70.29}}{\rsiup{(+0.68)}} & 74.94 & \rsichange{\textbf{75.72}}{\rsiup{(+0.78)}} & 77.89 & \rsichange{\textbf{78.74}}{\rsiup{(+0.85)}} \\
\midrule
\tablegroup{7}{Coding}
HumanEval & 78.66 & \rsichange{\textbf{84.15}}{\rsiup{(+5.49)}} & 82.32 & \rsichange{\textbf{84.15}}{\rsiup{(+1.83)}} & 84.76 & \rsichange{\textbf{85.98}}{\rsiup{(+1.22)}} \\
MBPP & 48.15 & \rsichange{\textbf{48.56}}{\rsiup{(+0.41)}} & 51.23 & \rsichange{\textbf{51.64}}{\rsiup{(+0.41)}} & 56.98 & \rsichange{\textbf{57.49}}{\rsiup{(+0.51)}} \\
\midrule
\textit{Average} & 72.35 & \rsichange{\textbf{74.08}}{\rsiup{(+1.73)}} & 74.74 & \rsichange{\textbf{75.69}}{\rsiup{(+0.94)}} & 77.28 & \rsichange{\textbf{78.03}}{\rsiup{(+0.75)}} \\
\bottomrule
\end{tabular*}
\end{table}

\subsection{Predicting Later Requests from a Fixed User History}
\label{sec:personal}

The general benchmarks measure what an agent can solve. Here we ask whether it can anticipate a user's later requests. We first vary the prompt, then test two ways of learning from past interactions. Both start from the same 4B RSI model at step 10 with Memory Pendant attached. One learns a shared adapter from other users. The other starts afresh for each evaluation user and learns only from that user's history.

\paragraph{Task and split.}
We derive a longitudinal evaluation from PersonalWAB~\citep{cai2025personalwab}. For the 100 users with the most tasks, we use a fixed history of up to five early instructions and up to 45 prior events. Each question asks which of four products the user requested later, though not necessarily next. We exclude the target from the history and sample three alternatives from other users, preferably in the same category. All four are catalog items, avoiding cues from synthetic distractors~\citep{10.1145/3770855.3818118}. The 2,000 questions (12--31 per user) measure preference prediction over fixed candidates. Appendix~\ref{app:personal} details the protocol.

\begin{table}[htbp]
\centering
\small
\caption{\textbf{Product prediction accuracy across 2,000 questions from 100 users.} Each question has equal weight. Chance accuracy is $25\%$. The three prompt conditions add context cumulatively. The two changes measure gains from adding the profile and history together ($\Delta_H$) and then adding topics ($\Delta_T$), in percentage points. Bold scores highlight the two history conditions after shared training.}
\label{tab:personal-context}
\setlength{\tabcolsep}{4pt}
\begin{tabular*}{\linewidth}{@{\extracolsep{\fill}}lrrrrr@{}}
\toprule
\textbf{Model} & \textbf{Question only} & \textbf{+ Profile and history} & \textbf{+ Topics} & $\boldsymbol{\Delta_H}$ & $\boldsymbol{\Delta_T}$ \\
\midrule
Qwen3-4B Base  & 25.10 & 38.05 & 38.30 & $+12.95$ & $+0.25$ \\
Qwen3-8B Base  & 25.30 & 47.65 & 46.20 & $+22.35$ & $-1.45$ \\
Qwen3-14B Base & 25.85 & 50.40 & 47.80 & $+24.55$ & $-2.60$ \\
\midrule
4B Instruct, Run A (step 28) & 25.00 & 37.65 & 37.80 & $+12.65$ & $+0.15$ \\
4B RSI, fused (step 10) & 25.25 & 38.05 & 38.10 & $+12.80$ & $+0.05$ \\
4B RSI, shared GRPO & 26.35 & \textbf{40.05} & \textbf{40.45} & $+13.70$ & $+0.40$ \\
\bottomrule
\end{tabular*}
\end{table}

\paragraph{Context ablation.}
Without user information, all six models score within $1.35$ points of chance (Table~\ref{tab:personal-context}). Adding the profile and history raises accuracy by $12.95$ to $24.55$ points for the three base models. The effect of appending five interest summaries is much smaller. The 4B base model gains $0.25$ points, while the 8B and 14B models lose $1.45$ and $2.60$ points. The highest score in this comparison is $50.40\%$ for the 14B base model with the profile and history alone.

\paragraph{Training on other users.}
The fused model has seen no PersonalWAB training examples. For shared GRPO, 530 of 600 other users supply training or validation questions. We update the adapter and router. With profiles and histories, accuracy rises from $38.05\%$ to $40.05\%$. With topics also provided, it rises from $38.10\%$ to $40.45\%$, or 47 additional correct answers. Accuracy also increases by $1.10$ points without user information.

\paragraph{Learning from one user's past.}
For each user we turn historical events into labeled examples. The model sees a prefix of the history and predicts a later product that is still within the history window. We fit a private low-rank adapter~\citep{hu2022lora} and router by supervised fine-tuning (SFT) on the correct option letter. A KL threshold triggers a rollback if the update changes the policy too much. We evaluate the same future questions with profiles, histories and topics before and after this procedure. Each score averages three greedy passes with reshuffled batches. Here we weight each user equally, so the paired scores are on a different basis from Table~\ref{tab:personal-context}.

\begin{figure}[htbp]
\centering
\includegraphics[width=\linewidth]{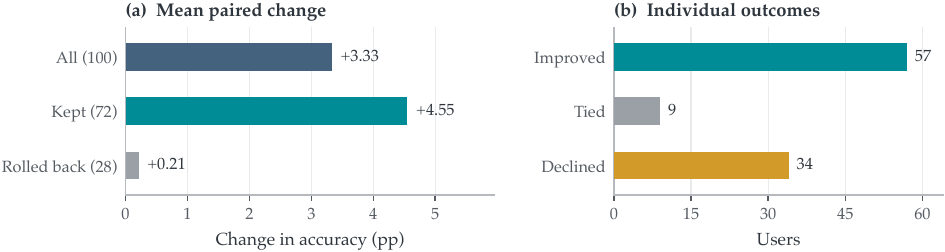}
\caption{\textbf{Private adaptation across all 100 users.} Panel (a) groups users by the KL rollback decision. The overall mean and the counts in (b) include all 28 rollbacks.}
\label{fig:personal-adaptation}
\end{figure}

Mean accuracy rises from $37.70\%$ to $41.03\%$. The mean paired gain is $3.33$ percentage points ($95\%$ bootstrap interval $[1.47, 5.28]$) and the median is $2.19$. Of the 100 users, 57 improve, nine tie and 34 decline (Figure~\ref{fig:personal-adaptation}). A two-sided exact sign test on the 91 non-ties gives $p=0.0206$ (unadjusted).

The 72 users whose updates were kept gain $4.55$ points on average (paired $t=3.51$, $p<0.001$ within this subset). For the 28 users whose updates triggered the KL rollback, accuracy changes by $+0.21$ points on reevaluation with the original weights.

\newpage
\paragraph{Why use supervised updates?}
Two preliminary per-user GRPO runs yield average changes of $-0.16$ and $+0.43$ points. Only 93 of 575 sampled groups ($16.2\%$) in the GRPO diagnostic have nonzero advantages. If all eight responses are correct or all are wrong, the group provides no relative reward signal. SFT can use the recorded product as a target for every history example. Table~\ref{tab:personal-updates} gives the sample budget for each run.

\subsection{Memory and Reward Ablations}
\label{sec:memory-ablations}

\subsubsection{Complementarity of Parametric Memory}

Memory alone slightly reduces perplexity on domain text but more than doubles it on general text (Table~\ref{tab:memory-fixed}). Mixing the two predictive distributions improves both panels relative to the agent alone. The larger memory weight ($0.40$) works better on domain text and the smaller one ($0.15$) on general text. This difference motivates learning a context-dependent weight.

\begin{table}[htbp]
\centering
\small
\caption{\textbf{Perplexity with and without memory.} We evaluate 19,049 domain blocks and 971 general blocks. Parentheses give differences from the displayed scores of the agent without memory.}
\label{tab:memory-fixed}
\setlength{\tabcolsep}{12pt}
\rsideltaas{(+18.2133)}
\begin{tabular}{@{}lrr@{}}
\toprule
\textbf{Prediction Method} & \textbf{Domain-Text PPL} $\downarrow$ & \textbf{General-Text PPL} $\downarrow$ \\
\midrule
Agent without memory & \rsichange{3.9607}{} & \rsichange{12.5367}{} \\
Memory module alone & \rsichange{3.8488}{\rsidown{($-$0.1119)}} & \rsichange{30.7500}{\rsiup{(+18.2133)}} \\
Fusion, memory weight 0.15 & \rsichange{3.3375}{\rsidown{($-$0.6232)}} & \rsichange{11.5261}{\rsidown{($-$1.0106)}} \\
Fusion, memory weight 0.40 & \rsichange{3.2249}{\rsidown{($-$0.7358)}} & \rsichange{12.1265}{\rsidown{($-$0.4102)}} \\
\bottomrule
\end{tabular}
\end{table}

On a separate panel of 65 domain blocks and 100 general blocks, capping the learned memory weight at $0.05$ raises negative log-likelihood (NLL) from $0.9024$ to $0.9994$ on domain text and from $2.4051$ to $2.4349$ on general text. Both values remain below the corresponding baseline losses of $1.1031$ and $2.5003$. The cap thus trades some predictive accuracy for a bound on the contribution of memory.

\subsubsection{Diversity Rewards and Predictive Quality}

We compare a router trained by cross-entropy (CE) with routers that also reward diversity across generated drafts. An anchor penalizes changes from the CE router. Without anchoring, the representation reward increases general NLL by $0.0103$ and the lexical reward by $0.0026$ (Table~\ref{tab:memory-novelty}).

At anchor strength 1, both increases shrink to $0.0002$. From 8 to 32 samples, lexical losses are unchanged to four decimals. Unrounded representation losses fall by $0.000120$ (domain) and $0.000081$ (general).

\begin{table}[htbp]
\centering
\small
\caption{\textbf{Router objectives and next-token prediction.} All rows use the same 65 domain blocks and 971 general blocks. Parentheses give differences from the displayed CE scores. A zero anchor leaves the diversity objective unconstrained. Group size is eight unless otherwise indicated.}
\label{tab:memory-novelty}
\setlength{\tabcolsep}{9pt}
\rsideltaas{(+0.0000)}
\begin{tabular}{@{}llrr@{}}
\toprule
\textbf{Router Training Objective} & \textbf{Anchor} & \textbf{Domain NLL} $\downarrow$ & \textbf{General NLL} $\downarrow$ \\
\midrule
Cross-entropy only & --- & \rsichange{0.9024}{} & \rsichange{2.4320}{} \\
\midrule
Representation diversity & 0 & \rsichange{0.9060}{\rsiup{(+0.0036)}} & \rsichange{2.4423}{\rsiup{(+0.0103)}} \\
Representation diversity & 1 & \rsichange{0.9026}{\rsiup{(+0.0002)}} & \rsichange{2.4322}{\rsiup{(+0.0002)}} \\
Representation diversity & 10 & \rsichange{0.9025}{\rsiup{(+0.0001)}} & \rsichange{2.4321}{\rsiup{(+0.0001)}} \\
Lexical diversity & 0 & \rsichange{0.9039}{\rsiup{(+0.0015)}} & \rsichange{2.4346}{\rsiup{(+0.0026)}} \\
Lexical diversity & 1 & \rsichange{0.9025}{\rsiup{(+0.0001)}} & \rsichange{2.4322}{\rsiup{(+0.0002)}} \\
Lexical diversity & 10 & \rsichange{0.9024}{\rsiflat{(0.0000)}} & \rsichange{2.4321}{\rsiup{(+0.0001)}} \\
\midrule
Lexical diversity, 32 samples & 1 & \rsichange{0.9025}{\rsiup{(+0.0001)}} & \rsichange{2.4322}{\rsiup{(+0.0002)}} \\
Representation diversity, 32 samples & 1 & \rsichange{0.9024}{\rsiflat{(0.0000)}} & \rsichange{2.4321}{\rsiup{(+0.0001)}} \\
\bottomrule
\end{tabular}
\end{table}

\begin{figure}[htbp]
\centering
\includegraphics[width=\linewidth]{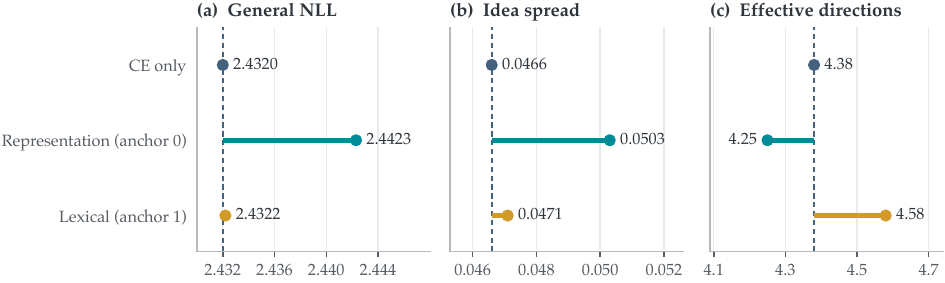}
\caption{\textbf{Prediction loss and draft diversity.} (a)~General NLL is the mean negative log probability of the observed next token on 971 general text blocks (Table~\ref{tab:memory-novelty}). Lower is better. (b)~Idea spread measures how much drafts on a topic differ in content. (c)~The effective direction count shows whether this variation spans few or many axes. We compare 255, 254 and 255 drafts (top to bottom) on 32 shared topics. Dashed lines mark the CE baseline.}
\label{fig:reward-ablation-curves}
\end{figure}

The unanchored representation reward yields the largest idea spread but the fewest effective directions among the three routers in Figure~\ref{fig:reward-ablation-curves}. At anchor strength 1, the lexical reward increases both measures relative to CE while raising general NLL by $0.0002$.

An additional study rewards an API judge's assessment of task solvability (Table~\ref{tab:memory-judge-router} in Appendix~\ref{app:router}). Stronger anchoring reduces both domain and general NLL on that panel.

\newpage
\section{Historical Runs and Failure Analysis}
\label{sec:failure-cases}

A high pass rate can mean that the solver has improved, that the proposer has chosen an easier task, or that the verifier accepts an incomplete solution. We examine these cases in earlier training runs and compute benchmark changes within each evaluation batch.

\subsection{Benchmark Changes across Training Variants}
\label{sec:historical-benchmarks}

Table~\ref{tab:historical-core} compares two 4B runs and a supervised baseline with a common starting model. The MATH500 baseline in this batch is $94.60$, compared with $94.40$ in Table~\ref{tab:rsi}.

\paragraph{Run A.}
Run A (\emph{Moderate Gains} in Figure~\ref{fig:sample-selection}) stopped after 28 updates. Before step 29, the 95th percentile of KL reached $0.4707$, above the stopping threshold of $0.45$. Across all twelve benchmarks the unweighted mean rises from $68.16$ to $68.89$ ($+0.73$ points). Eleven scores rise and HumanEval is unchanged. Stronger tests reveal a regression outside this mean. HumanEval+ drops from $73.17$ to $71.95$, in contrast to the gain in the main 4B run.

\paragraph{Evaluation variability.}
The mean absolute difference between two evaluations of the starting weights was $0.50$ points. On AIME'24 the difference reached $1.77$ points, exceeding Run A's $1.66$-point gain. The AIME'24 baseline counted 51 unparsed responses as incorrect.

\paragraph{Run B.}
At step 30 (\emph{Easy-Task Drift}), MATH500 and OlympiadBench improve, while MinervaMath and HumanEval decline. We track how the task distribution changes over this run and its continuation to step 40. The SQL and retrieval evaluations in Section~\ref{sec:transfer} compare both checkpoints.

\begin{table}[htbp]
\centering
\small
\caption{\textbf{Earlier Qwen3-4B Instruct runs.} Runs A and B use steps 28 and 30, respectively. Rollout SFT uses selected RSI trajectories. Parentheses give differences between displayed scores in percentage points.}
\label{tab:historical-core}
\begin{tabular*}{\linewidth}{@{\extracolsep{\fill}}lrrrr@{}}
\toprule
\textbf{Benchmark} & \textbf{Original Model} & \textbf{RSI Run A} & \textbf{RSI Run B} & \textbf{Rollout SFT} \\
\midrule
\tablegroup{5}{Mathematics}
MATH500 & 94.60 & \rsichange{96.00}{\rsiup{(+1.40)}} & \rsichange{96.00}{\rsiup{(+1.40)}} & \rsichange{95.00}{\rsiup{(+0.40)}} \\
GSM8K & 93.86 & \rsichange{94.54}{\rsiup{(+0.68)}} & \rsichange{94.77}{\rsiup{(+0.91)}} & \rsichange{94.24}{\rsiup{(+0.38)}} \\
MinervaMath & 59.56 & \rsichange{60.29}{\rsiup{(+0.73)}} & \rsichange{58.82}{\rsidown{($-$0.74)}} & \rsichange{58.09}{\rsidown{($-$1.47)}} \\
OlympiadBench & 75.67 & \rsichange{75.96}{\rsiup{(+0.29)}} & \rsichange{77.00}{\rsiup{(+1.33)}} & \rsichange{74.63}{\rsidown{($-$1.04)}} \\
AMC'23 & 96.41 & \rsichange{97.27}{\rsiup{(+0.86)}} & \rsichange{97.34}{\rsiup{(+0.93)}} & \rsichange{95.31}{\rsidown{($-$1.10)}} \\
AIME'24 & 71.15 & \rsichange{72.81}{\rsiup{(+1.66)}} & \rsichange{72.19}{\rsiup{(+1.04)}} & \rsichange{67.08}{\rsidown{($-$4.07)}} \\
AIME'25 & 65.52 & \rsichange{66.46}{\rsiup{(+0.94)}} & \rsichange{65.31}{\rsidown{($-$0.21)}} & \rsichange{63.23}{\rsidown{($-$2.29)}} \\
\midrule
\tablegroup{5}{Knowledge}
SuperGPQA & 41.51 & \rsichange{42.06}{\rsiup{(+0.55)}} & \rsichange{42.29}{\rsiup{(+0.78)}} & \rsichange{40.96}{\rsidown{($-$0.55)}} \\
MMLU-Pro & 69.42 & \rsichange{70.33}{\rsiup{(+0.91)}} & \rsichange{70.35}{\rsiup{(+0.93)}} & \rsichange{69.08}{\rsidown{($-$0.34)}} \\
BBEH & 23.32 & \rsichange{23.87}{\rsiup{(+0.55)}} & \rsichange{23.67}{\rsiup{(+0.35)}} & \rsichange{22.57}{\rsidown{($-$0.75)}} \\
\midrule
\tablegroup{5}{Coding}
HumanEval & 78.66 & \rsichange{78.66}{\rsiflat{(0.00)}} & \rsichange{76.83}{\rsidown{($-$1.83)}} & \rsichange{76.22}{\rsidown{($-$2.44)}} \\
MBPP & 48.25 & \rsichange{48.46}{\rsiup{(+0.21)}} & \rsichange{48.36}{\rsiup{(+0.11)}} & \rsichange{48.25}{\rsiflat{(0.00)}} \\
\bottomrule
\end{tabular*}
\end{table}

\subsection{Curriculum Dynamics}
\label{sec:curriculum-dynamics}

\begin{figure}[htbp]
\centering
\includegraphics[width=\linewidth]{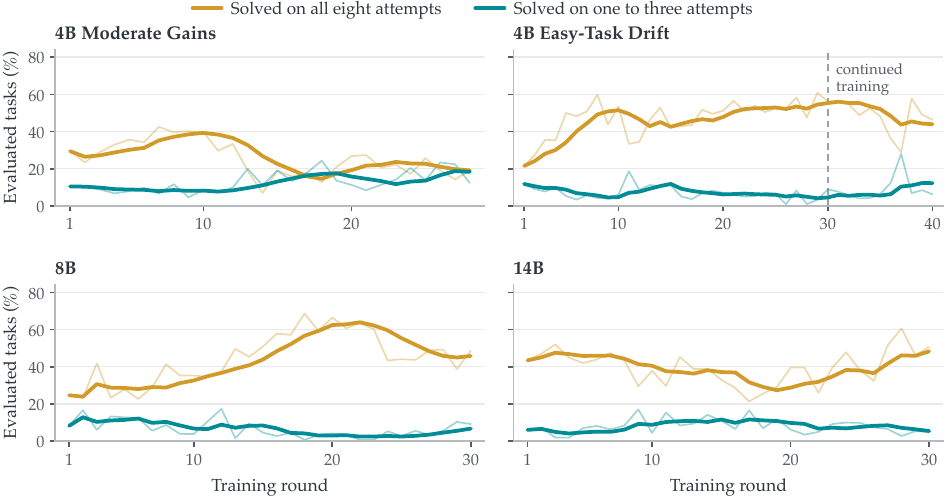}
\caption{\textbf{Task difficulty over training.} We count tasks with eight recorded solver outcomes. Thin lines show the percentage of tasks in each category per round. Thick lines pool task counts over the current round and up to four preceding rounds. The dashed line marks the end of round 30 in Run B, before ten further updates.}
\label{fig:curriculum-trajectories}
\end{figure}

In Run B, the share of tasks solved on all eight attempts rose from $34.2\%$ in rounds 1--5 to $55.3\%$ in rounds 26--30 (Figure~\ref{fig:curriculum-trajectories}, upper right). Over the same windows, the share solved on one to three attempts fell from $8.8\%$ to $4.6\%$. By rounds 36--40, these shares were $44.0\%$ and $12.3\%$, respectively.

Only tasks with both successes and failures yield variation in the binary solver reward. In Run B, their share fell from $55.3\%$ (252 of 456 tasks) in rounds 1--5 to $32.1\%$ (175 of 546) in rounds 26--30, then recovered to $41.8\%$ (228 of 546) in rounds 36--40.

In Run A, the share of tasks solved on all eight attempts fell from $30.2\%$ in the first five rounds to $19.1\%$ in the last five. At 8B, this share rose from $24.7\%$ in round 1 to $57.8\%$ in round 16, then fell to $48.6\%$ in round 30. At 14B, it fell from $43.4\%$ to $28.6\%$ and then rose to $50.5\%$ over the same rounds.

\subsection{Sample Admission Failures}
\label{sec:sample-admission}

\begin{figure}[htbp]
\centering
\includegraphics[width=\linewidth]{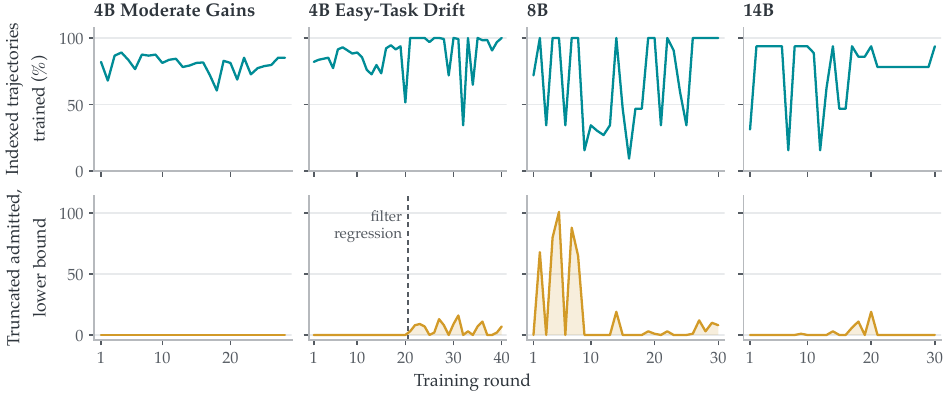}
\caption{\textbf{Training sample retention and truncation over 128 updates.} For each round, $N$ is the number of distinct indexed trajectories, $T$ the number used for training and $C$ the number marked as truncated. The top row shows $100T/N$. The bottom row shows $\max(0,T+C-N)$, a lower bound on the number of truncated trajectories used for training. The dashed line marks the filter failure in Run B.}
\label{fig:sample-selection}
\end{figure}

Keeping groups intact at batch boundaries can exclude many trajectories. At 8B, training retained only 72 of 238 trajectories ($30.3\%$) in round 11 and 56 of 207 ($27.1\%$) in round 12 (Figure~\ref{fig:sample-selection}). Dropping whole groups to fit the batch accounted for 162 of the 166 exclusions in round 11 and 148 of 151 in round 12.

The length filter also let truncated trajectories through. At 8B, training used all 256 trajectories in round 5, including 101 marked as truncated. In round 21 of Run B, the first after a restart, training used all 256 trajectories, including three marked as truncated. At 14B in round 20, 35 of 256 trajectories were truncated. With at most 221 complete trajectories, at least 19 of the 240 used for training were truncated.

\newpage
\subsection{Solver Errors and Verifier Gaps}
\label{sec:verifier-gaps}

\begin{figure}[htbp]
\centering
\includegraphics[width=\linewidth]{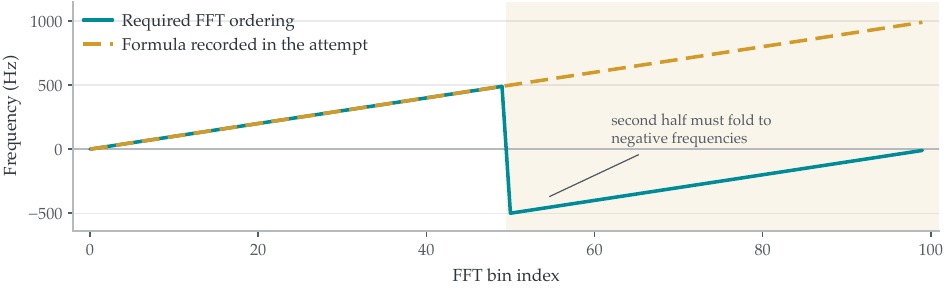}
\caption{\textbf{Incorrect FFT frequency bins in a failed solver attempt.} The two conventions agree up to bin 49 and diverge over the shaded half of the array, where the required bins fold to negative frequencies. Both curves follow the formulas recorded in the trajectory.}
\label{fig:solver-fft-error}
\end{figure}

A failed fast Fourier transform (FFT) task illustrates a numerical error (Figure~\ref{fig:solver-fft-error}). The task requests standard FFT frequencies for 100 samples at 1000~Hz. The solver writes $10k$ for every bin $k$, instead of switching to negative frequencies in the second half of the array. The stored attempt fails verification. The plotted curves are computed from the recorded solver formula and from the required FFT convention.

In two other tasks, the verifier can accept an answer that omits part of the requested work (Table~\ref{tab:verifier-gaps}). In each case six of eight attempts passed. Both checks would benefit from an independent calculation using the prescribed inputs.

\begin{table}[htbp]
\centering
\small
\caption{\textbf{Two verifier gaps found by reading the generated checks.} Each row names what the statement asks for and what the accompanying check actually tests.}
\label{tab:verifier-gaps}
\begin{tabularx}{\linewidth}{@{}l>{\raggedright\arraybackslash}X>{\raggedright\arraybackslash}Xr@{}}
\toprule
\textbf{Task} & \textbf{Required by the statement} & \textbf{Tested by the check} & \textbf{Passed} \\
\midrule
Eigensystem & A fixed $2\times2$ matrix and its eigenvalues & Agreement between the parameters and eigenvalues the solver itself wrote. The prescribed inputs are unchecked. & 6 of 8 \\
Spectrum & The full FFT power spectrum & DC power and spectral symmetry. Non-DC values are never recomputed. & 6 of 8 \\
\bottomrule
\end{tabularx}
\end{table}

\clearpage
\subsection{SQL and Retrieval Transfer}
\label{sec:transfer}

BIRD execution accuracy falls at every scale, while changes on Spider, CRAG and FreshQA vary in direction (Table~\ref{tab:transfer-cases}). Between steps 30 and 40 of Run B, BIRD drops by $0.39$ points, Spider by $0.48$, CRAG by $0.15$ and FreshQA by $0.50$. Spider and FreshQA remain above the original model. The share of tasks with mixed solver outcomes rises over this interval (Section~\ref{sec:curriculum-dynamics}). Missing search tools also disrupt task construction.

\begin{table}[htbp]
\centering
\small
\caption{\textbf{SQL and retrieval transfer.} BIRD and Spider use execution accuracy, FreshQA uses judge accuracy and CRAG penalizes wrong answers but allows abstention. Parentheses give changes from the original model on a percentage scale. Run B Continued is step 40. For Run A, we average five full CRAG evaluations (2,706 items each) with different sharding from the baseline. Qwen3.8-Max judges all 600 FreshQA items (100 dev, 500 test) for Run A.}
\label{tab:transfer-cases}
\begin{tabular*}{\linewidth}{@{\extracolsep{\fill}}lrrrr@{}}
\toprule
& \multicolumn{4}{c}{\textbf{Qwen3-4B Instruct}} \\
\cmidrule(l){2-5}
\textbf{Benchmark} & Original & Run A & Run B & Run B Continued \\
\midrule
BIRD & 35.98 & \rsichange{35.85}{\rsidown{($-$0.13)}} & \rsichange{35.53}{\rsidown{($-$0.45)}} & \rsichange{35.14}{\rsidown{($-$0.84)}} \\
Spider & 65.47 & \rsichange{65.09}{\rsidown{($-$0.38)}} & \rsichange{66.15}{\rsiup{(+0.68)}} & \rsichange{65.67}{\rsiup{(+0.20)}} \\
CRAG & $-$3.40 & \rsichange{$-$2.47}{\rsiup{(+0.93)}} & \rsichange{$-$4.47}{\rsidown{($-$1.07)}} & \rsichange{$-$4.62}{\rsidown{($-$1.22)}} \\
FreshQA & 30.67 & \rsichange{32.00}{\rsiup{(+1.33)}} & \rsichange{32.67}{\rsiup{(+2.00)}} & \rsichange{32.17}{\rsiup{(+1.50)}} \\
\bottomrule
\end{tabular*}

\vspace{8pt}

\begin{tabular*}{\linewidth}{@{\extracolsep{\fill}}lrrrr@{}}
\toprule
& \multicolumn{2}{c}{\textbf{Qwen3-8B Instruct}} & \multicolumn{2}{c}{\textbf{Qwen3-14B Instruct}} \\
\cmidrule(lr){2-3} \cmidrule(l){4-5}
\textbf{Benchmark} & Original & RSI & Original & RSI \\
\midrule
BIRD & 39.31 & \rsichange{38.85}{\rsidown{($-$0.46)}} & 44.92 & \rsichange{44.46}{\rsidown{($-$0.46)}} \\
Spider & 70.41 & \rsichange{70.89}{\rsiup{(+0.48)}} & 74.37 & \rsichange{74.18}{\rsidown{($-$0.19)}} \\
CRAG & $-$3.07 & \rsichange{$-$2.73}{\rsiup{(+0.34)}} & 8.76 & \rsichange{8.57}{\rsidown{($-$0.19)}} \\
FreshQA & 36.67 & \rsichange{36.33}{\rsidown{($-$0.34)}} & 42.17 & \rsichange{42.50}{\rsiup{(+0.33)}} \\
\bottomrule
\end{tabular*}
\end{table}

\subsection{SFT on RSI Trajectories}
\label{sec:rollout-sft}

We also evaluated full-parameter SFT on selected RSI trajectories. The corpus construction procedure retains successful, non-truncated solver trajectories and the highest-reward eligible proposer trajectory for each prompt. Cross-entropy supervision applies only to model-generated tokens. Table~\ref{tab:historical-core} shows nine declines, two gains and one tie. HumanEval fell from 78.66 to 76.22 and AIME'24 from 71.15 to 67.08. This run shows that selecting successful trajectories did not ensure capability retention. This full-model experiment uses generated trajectories, whereas the private adapters in Section~\ref{sec:personal} learn from observed history labels.

\section{Conclusion}
\label{sec:conclusion}

In this technical report, we present an open-source framework for data-free agentic recursive self-improvement. A shared policy learns by constructing and solving tasks in executable environments without a curated collection of problems and solutions. The \emph{do--check--describe} protocol grounds each task in an artifact the policy has built, while coverage-oriented curriculum initialization guides exploration beyond familiar topics.

Our experiments show higher mean scores across ten reasoning, knowledge, and coding benchmarks at all three model scales. In separate personalization experiments, learning from past interactions improves preference prediction on average even when the same user context is available at inference time. Our analysis of earlier training runs highlights the importance of maintaining a diverse curriculum of tasks that continue to challenge the evolving policy.

\paragraph{Limitations and Future Work.}
\label{sec:evaluation-plan}
Even after mutation testing, generated verifiers can overlook parts of a task specification, and a rising pass rate can reflect a shift toward easier tasks. We report one main training run per scale. Independent runs and controlled ablations would help quantify training variability and isolate the contributions of individual components. Our personalization experiments cover four-choice preference prediction in a single shopping domain, with gains varying across users. An important next step is to extend this framework to open-ended tasks and longer-term interactions while preserving general capabilities during continual adaptation.

\section{Contributors}
\label{sec:contributors}

Junming Liu, Zhicheng Zhang, Gongsheng Li, Yuze Zhao, and Yingda Chen
\clearpage

\setlength{\bibsep}{3.5pt plus 1pt minus 0.5pt}
\begingroup
\fontsize{8.8pt}{9.6pt}\selectfont
\bibliographystyle{technical_report}
\bibliography{references}
\endgroup

\clearpage
\appendix
\section{Implementation Details}
\label{app:implementation}

Table~\ref{tab:hparams} collects the training configuration described in Section~\ref{sec:experimental-setup}, and Table~\ref{tab:eval-protocol} summarizes the general and transfer evaluations. Appendix~\ref{app:personal} gives the separate protocol for predicting later requests.

\begin{table}[ht]
\centering
\small
\caption{\textbf{Training configuration for the main results.}}
\label{tab:hparams}
\begin{tabularx}{\linewidth}{@{}l>{\raggedright\arraybackslash}X@{}}
\toprule
\textbf{Setting} & \textbf{Value} \\
\midrule
\tablegroup{2}{Models and optimization}
Policy models & Qwen3-4B, Qwen3-8B and Qwen3-14B (instruction-tuned) \\
Algorithm & GRPO over jointly batched proposer and solver trajectories \\
KL reference & Frozen initial model \\
Learning rate & $5\times10^{-6}$ \\
KL coefficient & 0.02 \\
Maximum trajectory length & 16,384 tokens \\
Micro-batch size & 1 \\
Rollout context limit & 40,960 tokens \\
Overlength handling & Filtering enabled, length-penalty budget 8,192 tokens, buffer 4,096 tokens, maximum penalty 0.5 \\
\midrule
\tablegroup{2}{Task generation and rewards}
Proposals per group & 8 \\
Solver attempts per task & 8 \\
Group selection & Screen proposer and solver groups independently for reward variation \\
Solver training data & Attempts on the highest-reward task with 1--7 successes out of 8 \\
Verifier and statement writing & Qwen3.8-Max, from the build history and workspace. Only policy-generated tokens are optimized \\
Knowledge routing & One knowledge-conditioned and one open-ended group per card, in shuffled order (seed 1701) \\
Difficulty reward & Shifted Gaussian, $p_\star=0.2$, $\sigma=0.3$, zero when no attempt succeeds \\
Novelty floor & $\gamma=0.5$ \\
Solver reward & Binary verifier outcome \\
\bottomrule
\end{tabularx}
\end{table}

\begin{table}[ht]
\centering
\small
\caption{\textbf{Evaluation benchmarks and metrics.} Parentheses give benchmark sizes where fixed. Competition counts are problems, each scored over 32 samples. Inference uses bfloat16 without quantization. Context and generation limits are 40,960 and 32,768 tokens for mathematics and knowledge, and 32,768 and 16,384 tokens for code. SQL evaluations use a 12,288-token context limit. Decoding is greedy except where noted.}
\label{tab:eval-protocol}
\begin{tabularx}{\linewidth}{@{}l>{\raggedright\arraybackslash}X>{\raggedright\arraybackslash}p{0.36\linewidth}@{}}
\toprule
\textbf{Domain} & \textbf{Benchmarks} & \textbf{Metric} \\
\midrule
Mathematics & MATH500 (500), MinervaMath (272), OlympiadBench (674), GSM8K (1,319) & Accuracy (\texttt{math\_verify}, boxed fallback) \\
Competition math & AMC'23 (40), AIME'24 (30), AIME'25 (30) & Mean accuracy over 32 samples$^{\dagger}$ \\
Knowledge & SuperGPQA (26,529), MMLU-Pro (12,032), BBEH (4,520 in Runs A and B) & Accuracy \\
Code & HumanEval (164), HumanEval+ (164), MBPP (974) & pass@1 with executable tests \\
SQL & BIRD, Spider & Execution accuracy \\
Retrieval & FreshQA & Judge-based accuracy \\
 & CRAG & $100\times$ mean score ($+1$ correct, $-1$ wrong, $0$ abstain) \\
\bottomrule
\multicolumn{3}{@{}l}{\footnotesize $^{\dagger}$Temperature 0.6, top-$p$ 0.95, top-$k$ 20.}
\end{tabularx}
\end{table}

\begingroup
\setlength{\intextsep}{7pt plus 1pt minus 1pt}
\setlength{\parskip}{3pt}
\section{Personalization Protocol}
\label{app:personal}

\paragraph{Chronological construction.}
We pool PersonalWAB instructions from the original train and test partitions and construct a new split by user and time. We select the 100 users with the most tasks. Each history contains up to five early instructions and up to 45 purchase or review events before the cutoff, newest first. Histories contain 9--50 entries (median 40), with 54 users below 50. We take up to 40 later tasks per user and sample in round-robin order until we have 2,000 questions (median 18 per user). The targets come from 674 review, 659 search and 667 recommendation tasks.

\paragraph{Candidate selection.}
Each question asks, \emph{\textquotedblleft Based on my earlier requests, which of these am I most likely to ask for next?\textquotedblright} The target is the product in the selected later request. We draw distractors from other users, preferring the same leaf category and then the same main category. We deduplicate by product identifier and title and shuffle options with a seed derived from the user, timestamp and question index. We remove target titles from histories. Across all 2,000 questions, no target product appears in the corresponding history.

\paragraph{Inputs and scoring.}
The question-only condition includes the four options. The second condition adds a personalization instruction, the PersonalWAB user profile and the history. Each record supplies a timestamp, event type, request, product title and two category levels. In the third condition, \texttt{qwen4-max} extracts five topics with short descriptions from the same history. We insert them before the history. We decode greedily in bfloat16 with a 16,384-token context and at most eight generated tokens. We score the first answer letter from A through D.

\paragraph{Shared adapter.}
Of 600 candidates outside the evaluation set, 530 contribute examples. We exclude all 1,942 distinct evaluation target titles from the options. Training targets come from later instructions or events after the cutoff. The split contains 1,360 training and 200 validation questions. We train a rank-64 adapter and router with frozen memory and a maximum memory weight of $0.05$. Each step uses 128 groups of eight responses, temperature $1.0$, KL coefficient $0.02$, clipping threshold $0.2$ and learning rates of $10^{-5}$ for the adapter and $10^{-4}$ for the router. We stop if mean KL exceeds $0.25$ or its 95th percentile exceeds $0.55$. Step 6 reaches $0.79$ at the 95th percentile, so we evaluate step 5. Greedy validation accuracy is $50.00\%$ at step 2 and $51.00\%$ at step 4. The sampled pass rate fluctuates across the five updates (Table~\ref{tab:shared-trace}).

\begin{table}[htbp]
\centering
\small
\caption{\textbf{Shared GRPO training on other users.} Pass rates are measured on sampled training responses. The stopping rule also checks the 95th percentile of KL before each update.}
\label{tab:shared-trace}
\begin{tabular*}{\linewidth}{@{\extracolsep{\fill}}lrrrrr@{}}
\toprule
\textbf{Completed step} & \textbf{1} & \textbf{2} & \textbf{3} & \textbf{4} & \textbf{5} \\
\midrule
Sampled pass rate (\%) & 42.19 & 37.89 & 43.26 & 34.47 & 51.86 \\
Mean KL & 0.003 & 0.016 & 0.048 & 0.063 & 0.073 \\
Training loss & $-0.005$ & $-0.001$ & $-0.003$ & $+0.002$ & $+0.002$ \\
\bottomrule
\end{tabular*}
\end{table}

\paragraph{Private adapters.}
For each user, we select up to 24 targets from the user's history. Two sets of distractors and prefixes of up to 10 or 25 preceding records yield at most 96 training questions per user. We train a separate rank-64 adapter and router for two epochs with batch size 8, learning rates $10^{-5}$ and $10^{-4}$, respectively, and gradient norm clipping at 1. We roll back an update if the mean or 95th percentile of the estimated KL against the model without the adapter exceeds 8 or 16, respectively. Table~\ref{tab:personal-updates} compares the private update procedures.

\begin{table}[htbp]
\centering
\small
\caption{\textbf{Exploratory comparisons of private updates.} Each change is the mean within-user difference in accuracy, in percentage points. Each run covers 100 users. The SFT mean includes rollbacks. Sample budgets vary across runs.}
\label{tab:personal-updates}
\begin{tabular*}{\linewidth}{@{\extracolsep{\fill}}lrrrrr@{}}
\toprule
\textbf{Objective} & \textbf{Questions per user} & \textbf{Training} & \textbf{Learning rate} & \textbf{Users} & \textbf{Mean change} \\
\midrule
GRPO & 16 & 1 step & $5\times10^{-6}$ & 100 & $-0.16$ \\
GRPO & 32 & 2 steps & $10^{-5}$ & 100 & $+0.43$ \\
SFT & Up to 96 & 2 epochs & $10^{-5}$ & 100 & $\boldsymbol{+3.33}$ \\
\bottomrule
\end{tabular*}
\end{table}

\paragraph{Weighting and repeated evaluation.}
With $m_u$ questions for user $u$, let $a_u$ denote that user's accuracy in percent. Table~\ref{tab:personal-context} reports $\sum_u m_u a_u/\sum_u m_u$. Weighting the 100 users equally instead, the respective gains from adding profiles and histories are $14.23$, $24.20$ and $26.51$ points for the 4B, 8B and 14B base models (paired comparisons across users, all $p<10^{-12}$). Adding topics changes these user means by $-0.05$, $-1.60$ and $-3.18$ points. The difference between weighting schemes matters most for the small 4B topic effect, which changes sign.

Repeated greedy passes with unchanged weights showed a single-pass standard deviation of about $5.4$ points per user. For private SFT we average each user's paired differences over three passes, then average over all 100 users. Mean changes by starting accuracy are $+8.06$ points below $30\%$ ($n=24$), $+2.63$ from $30\%$ to below $50\%$ ($n=56$), and $-0.38$ at or above $50\%$ ($n=20$). Because these groups are defined by a noisy baseline, regression to the mean may contribute to this pattern.

\paragraph{Paired inference.}
For the mean gain, we resample 100 users with replacement 10,000 times (seed 1701) and take the 2.5th and 97.5th percentiles. Excluding nine ties, the two-sided sign test gives $2\Pr\{\mathrm{Binomial}(91,0.5)\leq34\}=0.0206$.

\endgroup

\section{Router Training with a Solvability Judge}
\label{app:router}

We train a router on an API judge's assessment of task solvability. All four settings reduce NLL on 32 domain and 200 general blocks (Table~\ref{tab:memory-judge-router}). Raising the anchor strength from 1 to 20 reduces NLL by only $0.0002$ and $0.0006$, respectively. These scores measure prediction loss.

\begin{table}[htbp]
\centering
\small
\caption{\textbf{Router trained on judge scores.} Parentheses show changes from the base model on the same panel.}
\label{tab:memory-judge-router}
\setlength{\tabcolsep}{9pt}
\rsideltaas{($-$0.0000)}
\begin{tabular}{@{}llrr@{}}
\toprule
\textbf{Router Training Objective} & \textbf{Anchor} & \textbf{Domain NLL} $\downarrow$ & \textbf{General NLL} $\downarrow$ \\
\midrule
Base model, no router & --- & \rsichange{1.2483}{} & \rsichange{2.5220}{} \\
Judge score & 0 & \rsichange{1.0709}{\rsidown{($-$0.1774)}} & \rsichange{2.4530}{\rsidown{($-$0.0690)}} \\
Judge score & 0.1 & \rsichange{1.0606}{\rsidown{($-$0.1877)}} & \rsichange{2.4415}{\rsidown{($-$0.0805)}} \\
Judge score & 1 & \rsichange{1.0535}{\rsidown{($-$0.1948)}} & \rsichange{2.4265}{\rsidown{($-$0.0955)}} \\
Judge score & 20 & \rsichange{\textbf{1.0533}}{\rsidown{($-$0.1950)}} & \rsichange{\textbf{2.4259}}{\rsidown{($-$0.0961)}} \\
\bottomrule
\end{tabular}
\end{table}

\begingroup
\setlength{\intextsep}{7pt plus 1pt minus 1pt}
\setlength{\parskip}{3pt}
\section{Engineering Validation Run}
\label{app:engineering}

\subsection{Validation Setup}

The Qwen3.5-4B run \texttt{pr-world-smoke-3} (October 19, 2026) used four local workspaces for forensics, web research, SQL and document retrieval, with four documents, twelve incident rows, seven frozen search documents and 429 knowledge cards. Table~\ref{tab:setup} gives the run configuration.

\begin{table}[!htbp]
\centering
\small
\caption{\textbf{Smoke-test configuration.}}
\label{tab:setup}
\renewcommand{\arraystretch}{1.00}
\begin{tabular*}{0.82\linewidth}{@{\extracolsep{\fill}}lr@{}}
\toprule
\textbf{Setting} & \textbf{Value} \\
\midrule
Concurrent environment slots & 4 \\
Maximum interaction turns & 6 \\
Proposals per group & 4 \\
Solver attempts per task & 2 \\
Accepted number of successful solver attempts & 0--2 out of 2 \\
Training batch size & 8 trajectories \\
Mini-batch size & 4 \\
Micro-batch size & 1 \\
Maximum sequence length & 16,384 tokens \\
Maximum generation length & 4,096 tokens \\
Optimizer updates & 2 \\
KL penalty coefficient & 0 \\
Random seed & 1701 \\
Generated seed keywords & 0 \\
\bottomrule
\end{tabular*}
\end{table}

\subsection{Observed Execution}

Two updates used four proposals and four solutions. Of 340 episodes recorded through shutdown, 10 ($2.9\%$) were retained (Table~\ref{tab:smoke}). Unparseable checks and empty workspaces account for 238 of 330 rejections ($72.1\%$).

\begin{table}[!htbp]
\centering
\small
\caption{\textbf{Proposal episodes and tool requests.} Tool counts include unsuccessful calls.}
\label{tab:smoke}
\renewcommand{\arraystretch}{1.00}
\begin{tabular*}{0.82\linewidth}{@{\extracolsep{\fill}}lr@{}}
\toprule
\textbf{Observation} & \textbf{Count} \\
\midrule
\tablegroup{2}{Proposal episodes}
Recorded proposal episodes & 340 \\
Episodes with at least one \texttt{world\_*} tool call & 83 \\
Episodes recording a knowledge-card seed & 168 \\
Proposals retained & 10 \\
Proposals rejected & 330 \\
\midrule
\tablegroup{2}{Reasons for rejection}
Check could not be parsed & 136 \\
Workspace left empty & 102 \\
Verifier failed to execute & 68 \\
Episode cut short & 23 \\
Statement over length & 1 \\
\midrule
\tablegroup{2}{Requested tool calls}
Inspect world schema (\texttt{world\_schema}) & 489 \\
Search documents (\texttt{web\_search}) & 117 \\
Fetch a page (\texttt{fetch\_page}) & 27 \\
Read a world document (\texttt{world\_doc}) & 6 \\
Query the world database (\texttt{world\_sql}) & 3 \\
\bottomrule
\end{tabular*}
\end{table}

Before the final-batch ingestion fix, the ledger recorded seven of the ten retained proposals.
\endgroup

\end{document}